\documentclass[11pt]{article}
\usepackage[T1]{fontenc}
\usepackage[utf8]{inputenc}
\usepackage[margin=2.3cm]{geometry}
\usepackage{lmodern}
\usepackage{helvet}

\usepackage{setspace}
\usepackage{graphicx}
\usepackage{pdfpages}
\usepackage{booktabs}
\usepackage{tabularx}
\usepackage{xcolor}
\usepackage[super,sort&compress,comma]{natbib}
\usepackage[colorlinks=true,allcolors=blue!50!black]{hyperref}
\usepackage{amsmath}
\usepackage{caption}
\title{Language-model agents trained on expert analyses reconstruct coherent X-ray diffraction data}
\author{David Simonne\textsuperscript{1,2,*}, Ewen Bellec\textsuperscript{1}, Vincent Favre-Nicolin\textsuperscript{1}, Tobias U. Sch\"ulli\textsuperscript{1},\\ Ericmoore Jossou\textsuperscript{2}, Sayantan Mondal\textsuperscript{2} and Steven J. Leake\textsuperscript{1}\\[4pt]
\footnotesize \textsuperscript{1}ESRF, The European Synchrotron, 71 Avenue des Martyrs, 38000 Grenoble, France\\
\footnotesize \textsuperscript{2}Materials in Extreme Environments Laboratory, Massachusetts Institute of Technology, Cambridge, MA 02139, USA\\
\footnotesize \textsuperscript{*}Corresponding author: simonne@esrf.fr}
\date{}

\begin{document}
\maketitle
\onehalfspacing

\begin{abstract}
\noindent
Coherent X-ray diffraction imaging techniques map strain inside crystals with nanometer spatial resolution, but analyses rely on expert-guided non-convex phase retrieval procedures, where each dataset requires careful tuning of algorithm chains and candidate solutions.
Here we show that training supplies judgement to language-model agents, reaching expert results via skills, robust procedures distilled from supervised analyses.
Trained at the ESRF beamline ID01, an agent reconstructs complete coherent diffraction imaging datasets in agreement with an expert, where the expert's own sequence of algorithms without per-scan decisions solved only a quarter of the strained scans.
A fresh agent given only the skills repeated the analysis from scratch and, on the scans it solved, matched the expert's fine-tuned results nearly as closely as the trained agent, with 14.6 GPU-hours against 112 for the whole training analysis.
The agent now runs for the beamline's users, and their feedback extends its skills.
\end{abstract}

Fourth-generation synchrotrons deliver high fluence coherent X-ray beams, which allow nanodiffraction beamlines such as ID01 at the ESRF to image strain, lattice tilt and structure inside crystals at high spatial and strain resolution\cite{leake2019,richard2023}.
Bragg coherent diffraction imaging (BCDI) recovers the three-dimensional displacement field of a crystal from the intensity around Bragg reflections\cite{robinson2009,pfeifer2006,miao1999}.
Bragg ptychography extends it to larger crystals by scanning the beam\cite{chamard2015,hruszkewycz2017,li2021bp}.
Scanning X-ray diffraction microscopy (SXDM) and dark-field X-ray microscopy (DFXM) map strain and tilt directly from the measured intensities\cite{chahine2014,simons2015,zhou2025}, completing the set of diffraction imaging techniques at ID01 by providing larger fields of view or surface sensitivity.

The coherent techniques rest on phase retrieval, a non-convex inverse problem in which real-space constraints steer the solution towards the correct answer, without guaranteeing that iterative algorithms reach it.
Today, the use of iterative algorithms is well established\cite{fienup1982,luke2005,marchesini2003}, and optimised to run in minutes on graphics processors\cite{pynx}.
Neural networks\cite{cherukara2018,wu2021,yao2022,masto2025cnn} and automatic differentiation\cite{maddali2023,masto2026convexad} offer fast alternatives while packages from several research facilities cover the pipeline from detector frames to strain\cite{pynx,cdiutils,bonsu,cohere,pycxim,gwaihir}.
However, a reconstruction remains a multi-parameter problem highly tuned for each dataset: e.g., which support to trust, which of many candidate solutions is correct, and what to do when a recipe fails.
The right choices depend on the sample and measurement, so a fixed pipeline cannot make them in advance.
In practice, experts trained over years still provide guidelines for complex datasets, often days or weeks after the beamtime, when the result can no longer change what is measured, which hinders community growth.

Language-model agents take decisions of this kind.
They run data analysis pipelines, inspect its results, including images, and change strategy, therefore increasing the qualitative output of coherent diffraction imaging beamlines, but only if properly trained.
At light sources, agents have operated an X-ray nanoprobe and learned on the job\cite{vriza2025}, automated microscopy workflows with vision-language models\cite{du2026eaa}, run accelerator experiments\cite{hellert2025} and tuned ptychographic reconstructions\cite{yin2024pear,yin2026evolve}.
Deployment at user facilities is now being organised\cite{du2026deploy}, with agents that control instruments or run well-conditioned reconstructions.
Whether a general-purpose agent can act as a solver of the non-convex inverse problems of coherent diffraction imaging, to the standard of an expert, and what it needs to do so, has not been tested.
Expert knowledge can be given to an agent as skills, folders of instructions and scripts that it loads when a task requires them\cite{anthropic2025skills}, and skill libraries are being written for research\cite{kassis2026skills,deng2026atomistic}.

In this work, we show that training makes an agent reliable for coherent diffraction data analysis.
In SXDM and DFXM, the real space maps directly follow from reciprocal space intensities, and errors can be caught by checks against the data \cite{garriga2023darfix}.
In Bragg ptychography, the overlap of beam positions constrains the solution, and today the open questions are first those of acquisition \cite{li2026sparse}.
BCDI rests on a single diffraction pattern, and part of what a correct reconstruction needs, such as the orientation, shape, homogeneity of the crystal, can be difficult to infer from highly strained datasets, typically requiring an expert's decisions.
We show that a trained agent reconstructs complete BCDI experiments in agreement with an expert, including strongly strained states on which a fixed recipe fails.
A fresh agent equipped only with the skills reproduces this analysis blind at a fraction of the cost.
Today, such agents help pilot data collection and analyse data during the beamtime, removing code and review bottlenecks that have long hindered the development of CDI-based techniques.

\section*{Results}

\subsection*{Skills carry the judgement that packages lack}
\begin{figure}[!tbp]
\centering
\includegraphics[width=\textwidth]{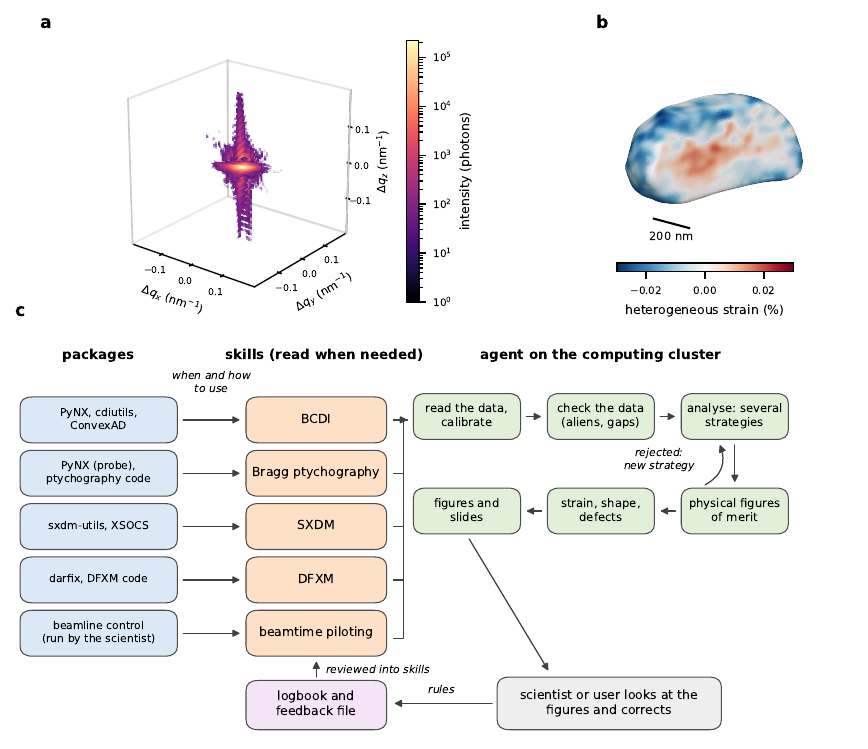}
\caption{\textbf{A trained agent for coherent diffraction analysis.} \textbf{a}, Three orthogonal planes through the measured Bragg peak of a strongly strained nanocrystal, with $\Delta q$ measured from the peak maximum ($z$ vertical). \textbf{b}, Surface of the crystal reconstructed by the agent from these data, coloured by heterogeneous strain. \textbf{c}, The packages of each technique, the skills that state when and how to use them, and the agent's loop on the computing cluster. The scientist or user looks at the agent's figures; corrections are written in the logbook and, after review, into the skills.}
\label{fig:schematic}
\end{figure}

The agent was set using a language model (Claude Opus 5.5, Anthropic) in Claude Code, an environment in which the model executes shell commands, reads and edits files, looks at images and submits jobs to the ESRF computing cluster (Fig. \ref{fig:schematic}; Methods).
In order to avoid conflicts between multiple instances, each user's agents only writes only in its own folders, and does not control the instrument but rather suggests commands that the scientist runs.
A package states what an operation does; a skill states when to use it, in which order, and most importantly how to tell that it has failed (Supplementary Table~1, Supplementary Note~1).
Today, the ID01 Agent toolkit\cite{id01toolkit} covers BCDI, Bragg ptychography, SXDM, DFXM and the piloting of a beamtime.

The skills were learned while the agent analysed experimental datasets, and presented its results to scientists.
Each correction was recorded with its reason in the agent's logbook, and---once an analysis was complete---its rules were condensed into skills (Fig. \ref{fig:schematic}c).
Around the skills, the toolkit provides runners, scripts that take a scan from raw frames to a post-processed object as dependent cluster jobs, record every parameter and figure of merit, and can be rerun unchanged.
All commands that are run on a dataset are logged for data analysis reproducibility.
The agent also tests what it changes, new code passes unit and regression tests on the cluster before it is used, code that writes commands for the instrument is tested against a mock of the control-system session (Methods).

\subsection*{The trained agent reconstructs a whole BCDI experiment in agreement with an expert}
The training session is based on scans of three dewetted nanocrystals, named by what matters for phase retrieval: twinned, moderately strained and strongly strained (phase range of the expert's reconstructions up to $2.5\pi$, $2.8\pi$ and $4.3\pi$; Methods).
From raw detector frames, the agent calibrated the geometry, removed detector gaps and parasitic peaks, phased every scan, selected and combined runs, and computed displacement and strain with the same packages as the expert\cite{pynx,cdiutils}.
The expert's results evaluated the agent's and never entered its reconstructions (Methods).

\begin{figure}[!tbp]
\centering
\includegraphics[width=\textwidth]{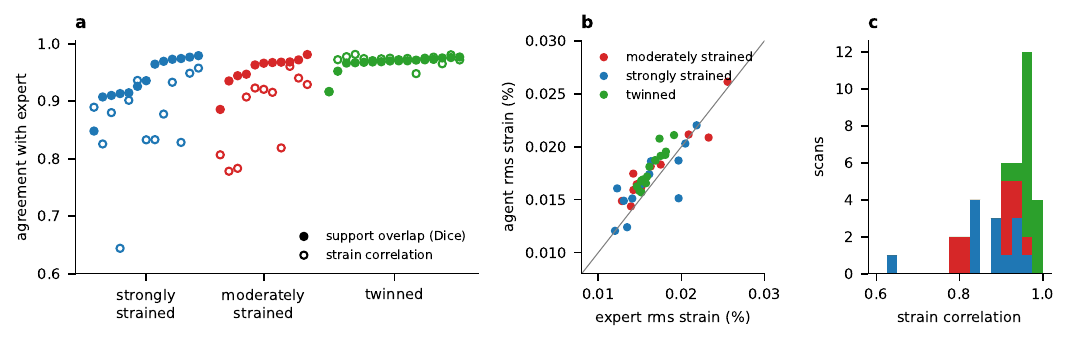}
\caption{\textbf{The trained agent against the expert across three nanocrystals.} \textbf{a}, Support overlap (Dice coefficient, filled) and Pearson correlation of the heterogeneous strain (open) between the agent's and the expert's reconstructions, for the 40 scans with a final expert reconstruction, sorted within each crystal. \textbf{b}, Root-mean-square heterogeneous strain, agent against expert. \textbf{c}, Distribution of the strain correlation, stacked by crystal.}
\label{fig:comparison}
\end{figure}

On the scans with a final expert reconstruction, the supports agree with a median Dice coefficient (twice the common volume divided by the sum of the two volumes) of 0.97 and the heterogeneous strain fields with a median voxel-wise Pearson correlation of 0.93 (Fig. \ref{fig:comparison}).
Treating every file alike also exposed errors that are easily missed by hand, such as a placeholder detector distance in early data files.

\subsection*{Physical criteria and expert priors solve the strongly strained states}
Strongly strained crystals are most challenging as their Bragg peaks lose centro-symmetry\cite{minkevich2008}, and support-based phase retrieval is less successful when the phase extends beyond $\pm\pi/2$\cite{newton2010}, as it does in most of our scans.
Moreover, as algorithm chains rely on updating the support by thresholding the amplitude of the current estimate (shrink-wrap \cite{marchesini2003}), strong phase gradients make this worse, the amplitude there is low, so the threshold cuts those regions out of the support and the object shrinks to a smaller or sheet-like shape that still fits the measured intensities.
The expert's own sequence of algorithms, applied to every scan of the two strained crystals without his per-scan supports and thresholds, matched his reconstructions on only 6 of 24 scans (25\%; Methods).
On the most strained states, the agent's first recipe converged to compact objects four times too small that fitted the data as well as the correct ones, a typical error of phase retrieval pipelines, that while correct numerically are nonsensical physically, and only caught by experts in the most intricate cases (e.g. by prior knowledge based upon sample preparation).
Recent metrics such as the log-likelihood of the data (LLK)\cite{favrenicolin2020}, even in its free form evaluated on pixels excluded from phasing, was unrelated to the distance from the expert's object solution (Supplementary Fig. 3).

The skills replace this blind spot with physical criteria that are typically caught by expert review.
The criteria are the size of the support, its solidity (the fraction of its convex hull that it fills, which drops when shrink-wrap carves the object), the agreement between the autocorrelation of the object and the Fourier transform of the data, and the consistency of shapes along a series.
A rejection sends the agent to a new strategy, which learned skills aim to make more robust over time.
The data alone did not suffice, and additional advice came from the expert (Table~\ref{tab:learning}).
Dewetted crystals have their large interface facet at the bottom, which breaks the centro-symmetry of the shape and so selects the object over its conjugate twin.
Faceted crystals have convex supports, and the gap inside the twinned crystal is physical.
The expert also showed what a good reconstruction looks like, a homogeneous modulus with sharp facets, and the agent judges its candidate objects from their images as well as from numbers.
With these priors, the agent outlined each strained scan of the training campaign with \texttt{ConvexAD}\cite{masto2026convexad}, an automatic-differentiation method for convex particles, with detector gaps excluded from its loss\cite{favrenicolin2020}, and kept the convex hull as an initial support for phase retrieval.
Without information from other scans or from the expert, this gave the expected object on 22 of the 25 strained scans, with a better fit to the data than the agent's earlier reconstructions, which had shared one support along each series.
The \texttt{ConvexAD}-based reconstructions are the training campaign's final results for 21 scans (Fig. \ref{fig:comparison}; Methods).
The decisive steps of this learning took place within the first 22 hours of the agent's working time (Supplementary Fig. 1).

\begin{table}[!tbp]
\centering\small
\caption{\textbf{What the expert supplied.} Interventions that the agent could not replace by its own tests, with the rule it recorded, now part of the skills.}
\label{tab:learning}
\begin{tabularx}{\textwidth}{@{}>{\raggedright\arraybackslash}p{2.4cm}>{\raggedright\arraybackslash}p{6.2cm}>{\raggedright\arraybackslash}X@{}}
\toprule
Problem & Expert input & Rule recorded \\
\midrule
Choice of runs & The best reconstruction has a homogeneous amplitude, clear facets and twin boundaries & Runs are never selected on LLK alone \\
Twin image & Dewetted crystals have their large interface facet at the bottom & Orientation fixed by the area of the interface facet \\
Support erosion & Faceted crystals have convex supports & Convex-hull support; solidity rejects collapsed objects \\
Strong strain & Start from a box when the peak is not centrosymmetric & A convex support outlined for each scan and kept fixed \\
Twin boundary & A gap inside a twinned crystal is physical & Surfaces set per crystal; the gap is never filled \\
Masking & Detector gaps cause artefacts in iterative phase retrieval\cite{masto2024gaps}; a neighbouring peak is removed by clustering\cite{alienclustering} & Gaps masked in every loss, parasitic peaks removed before phasing \\
\bottomrule
\end{tabularx}
\end{table}

\subsection*{A fresh agent with only the skills repeats the analysis blind}
A new agent was started with the trained skills and toolkit directives.
It was given the raw data and experimental logbook, and barred from the expert's results, the earlier analysis and the logbooks and memory of the training (Methods).
The agent worked by spawning a team, one session orchestrating the others\cite{hallie2026practices}.
An analyst agent ran each step, and an independent reviewer agent, which saw only the evidence (figures, tables and parameters), checked it at three review points, after the inventory and preprocessing of the data (detector geometry, centring, masks), after phasing, and after the final reconstructions.
The reviewer agent either passed the step, returned it for fixes or put a question to the scientist before the next step could start.
A single agent that loads skills can do as well as a predefined team of specialists, and intermediate review steps are often redundant\cite{martin2026harnesses}; we kept the reviewer separate so that it judged the evidence without the analyst's reasoning.

\begin{figure}[!tbp]
\centering
\includegraphics[width=\textwidth]{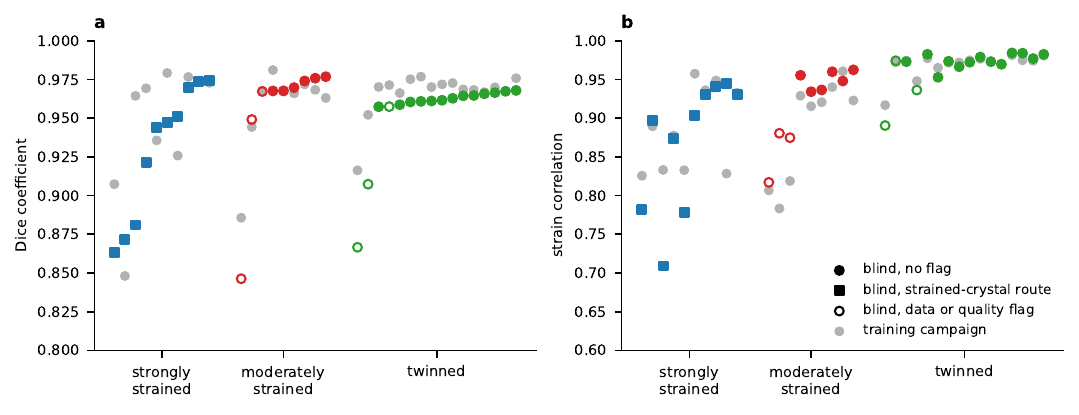}
\caption{\textbf{A fresh agent with only the skills, blind to every earlier result.} \textbf{a}, Support overlap (Dice coefficient) and \textbf{b}, Pearson correlation of the heterogeneous strain with the expert's reconstructions, on the agent's 10~nm grid, for the 35 scans that the blind agent solved and the expert finalised, sorted within each crystal. Coloured, blind agent: filled circles, reconstructions without flag; squares, the strained-crystal route: the two scans that gave the crystal's own shape and the scans started from it; open circles, data or quality flag. Grey, the training campaign on the same scans. Five scans are left outside: one rejected by the agent and four it did not phase.}
\label{fig:blind}
\end{figure}

On the 35 scans that were solved, and for which an expert reconstruction exists, the blind agent matches the expert with a median Dice coefficient of 0.96 and a strain correlation of 0.95, against 0.97 and 0.95 for the training campaign (the supervised analysis described above, on the same scans; Fig. \ref{fig:blind}a,b); the five scans that the blind agent did not solve include the training campaign's two lowest strain correlations (0.64 and 0.78), which is why its median here is higher than over the 40 scans of Fig.~\ref{fig:comparison} (0.93).
It used 14.6 GPU-hours, against 112 for the whole training campaign, which also included its dead ends and two crystals not discussed here (Supplementary Note~4).
A flag marks a reconstruction that the agent accepts with something to check, and flags are of three kinds (Fig. \ref{fig:blind}).
The first is a change of phasing route, which highlights the robustness of the skills.
On the strongly strained crystal, free phasing collapsed into thin sheets on 12 of its 14 scans.
On two scans, a minority of runs (2 of 16) reached a compact crystal, and these two independent solutions agree with each other (Dice 0.96 after twin alignment).
The agent therefore started each remaining scan from this shape and let the support evolve freely.
This gave the same compact crystal on eight more scans, with the object extending beyond its starting support; on the six scans started from each of the two shapes in turn, the result did not depend on the start (median Dice 0.97--0.99), and on one scan, free phasing without a starting shape reached the same object (Dice 0.98).

These ten reconstructions are flagged mainly because their shape relies on a support prior, a route related to seeding phase retrieval with a prior reconstruction\cite{pavlov2018} and to sharing information along a time series\cite{ulvestad2016}.
Their strain correlates with the expert's slightly better than the training campaign's (median 0.90 against 0.88), at a lower support overlap (0.95 against 0.97).
The second kind is a data flag: two scans were measured above the linear range of the detector, and masking the affected voxels did not improve them.
The third is a quality flag for a visible defect, on four scans: a domain cut by the support, a ragged edge or debris.
The reviewer sent every step back at least once, for a neighbour's peak left unmasked, masks that cut the crystal's own fringes, or a size criterion that depended on a regularisation weight; each was fixed before the next step.

The blind agent also carries out sanity checks on what it was given.
It fitted the detector geometry to the direct-beam scans and found distances 1.4--1.7\% shorter than those recorded by the control system, which sets the voxel size in the detector plane.
Without the expert's results it recovered the planar defect of the twinned crystal, on an inclined \{111\} plane, with a phase jump of about $2\pi/3$, as expected from a stacking fault or a twin lamella thinner than the resolution.

\subsection*{Analysis keeps pace with the measurement}
During experiments, a watcher now reads the metadata of new data file, recognises e.g. BCDI measurements (completed rocking scans), assigns each to a crystal from the position of the sample stage and submits the runners (Methods).
Reconstructions are available within minutes of acquisition, in time to help pilot the experimental strategy.
Unlike a script, the agent looks at each dataset and reports e.g. a split rocking curve, a hot detector pixel or a scan it cannot assign.
It also alerts the scientist when a reconstruction fails, and suggests what to try next.
Before the measurement, it prepares the work at the instrument, ranking candidate crystals in diffraction maps, fitting the centre of rotation and writing the alignment script, whose code is tested against a mock of the control system.
This results in a more effective use of the beamtime, with expected long term gains not only in data collection quality but in experimental feasibility and thus in scientific impact.

When asked, the agent phases interactively, as users do in graphical interfaces\cite{gwaihir}, removing the need for a human to watch every iteration, and enabling finer control of phase retrieval parameters than a fixed script.
It keeps one object on a graphics processor, applies a short chain of operators, looks at the amplitude and phase of the intermediate object, its fit to the data and the likelihoods, and chooses the next chain.
Phase retrieval thus becomes an experiment that the agent observes and reasons about, rather than a batch job judged only at its end.
This approach was impossible before large language models, that excel at improving their knowledge from text-based output. 
In this way, the agent realised that most random starts converged to a dense core inside a weak halo with an LLK similar to that of the correct, homogeneous object, a failure that no end-point metric reveals.
It then kept only the starts whose modulus filled the support after the first block of cycles, with a threshold set for each scan from its own traces, and added to a branch of \texttt{PyNX} a phase-preserving smoothing of the modulus, applied during phasing.
The weight of the first mode then rose on four of five scans (from 0.89--0.96 to 0.96--0.98) and was unchanged on the fifth, with unchanged strain (Supplementary Note~2).
Watching the likelihood itself, it also found that the value computed after a point-spread function had been set omitted the scale factor of the Fourier transform.
The agent thus contributes to code development: it proposes changes on branches of the packages, which the developers validate, review and merge.

\subsection*{The skills transfer to new instruments, techniques and users}
Skills learned on one experiment matter only if they can be generalised and carried over.
When asked to analyse BCDI data from another synchrotron, with a different diffractometer, detector and file format and no reference analysis, the agent wrote the loader and the calibration, phased all 25 scans and delivered a slide deck within three hours, validating nine scans by its own criteria and stating why it rejected the others; after review of the deck, 14 were validated (Methods).
The diagnosis, figures of merit and fallbacks of the BCDI skills applied unchanged; only the description of the instrument had to be written.

In Bragg ptychography, the overlap between successive beam positions constrains the solution, so phase retrieval relies less on expert judgement\cite{chamard2015,li2021bp}.
There the skills serve the measurement: the agent reconstructs the probe and each dataset and, from commissioning data, proposes the scan grid, exposure and attenuation that reach the required quality with less dose, written as commands for the scientist.

The agent has since run for users of the beamline on experiments outside the training campaign, among them dark-field X-ray microscopy, measurements of several reflections of one crystal, and the characterisation of focusing optics.
In each case the general procedures carried over; what was missing was knowledge of the instrument, which the users supplied during the beamtime and which enters the skills through the feedback loop described below.

\subsection*{Users run their own agent, and its feedback improves the skills}
\begin{figure}[!tbp]
\centering
\includegraphics[width=\textwidth]{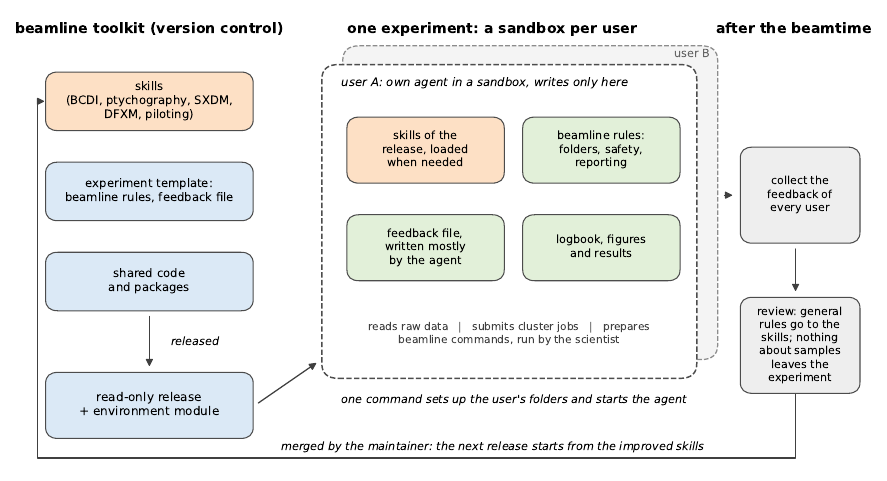}
\caption{\textbf{How users run the agent and how its feedback returns.} Left, the toolkit kept by the beamline staff under version control: skills, experiment template and shared code, released read-only with an environment module. Centre, one experiment: each user runs one command that creates their folders and starts their own agent in a sandbox, which loads the skills of the release, reads raw data, submits cluster jobs and prepares beamline commands (run by the scientist), but writes only in that user's folders. Right, after the beamtime, the feedback of every user is reviewed and general rules go into the skills of the next release.}
\label{fig:deployment}
\end{figure}

Users of ID01 start the agent with one command from their own account (Fig. \ref{fig:deployment}).
It runs in a sandbox in which it reads the raw data and submits cluster jobs, but writes only in the user's folders (Methods).
The skills are those of the current release of the beamline toolkit, kept under version control by the beamline staff.
During the beamtime, the agent writes in a feedback file what serves later experiments by correcting a procedure that had to change, a missing check, or a problem with the environment.
After the beamtime the feedback is reviewed, and general rules enter the skills of the next release; nothing specific to a user's samples or experiments does.
The agent toolkit can also be exported to help users analyse data after the beamtime, and to other beamlines and facilities.
It can also help design new experiment by providing advice on the beamline's capabilities and operation.

\section*{Discussion}
For coherent diffraction imaging, the limit of automated analysis is partly the judgement around phase retrieval: recognising that a likelihood accepts a wrong object, or that a support has carved the crystal.
This judgement is not in the packages: the expert's own sequence of algorithms, without his per-scan decisions, solved only a quarter of the strained scans.
Training it on real analyses, with an expert correcting its figures, made it match the expert across a whole experiment, and the blind repetition shows that what was learned lives in the skills, not in one session: a new agent applied it to raw data and, on the scans it solved, matched the expert nearly as closely with an eighth of the GPU-hours of the whole training analysis, while finding what the training had missed.
Training agents at synchrotrons is thus a way to capture and transfer expert knowledge, and to make it available to users during beamtime.
Where errors can be checked against the data, as in SXDM and DFXM, skills mostly encode corrections and checks; where the data do not determine the answer, as in BCDI, they must also carry the expert's priors on shape, orientation and defects.

This places our work beside agents that run instruments\cite{vriza2025,du2026eaa,hellert2025} and tune or evolve reconstruction algorithms\cite{yin2024pear,yin2026evolve}.
Those agents act where the physics gives a clear objective; ours acts where the objective is ambiguous and must be supplied by physical criteria and expert priors.
The two are complementary: an agent that measures and an agent that knows when a reconstruction is wrong together close the loop from beam to result within the beamtime.
Unlike skill libraries written in advance\cite{kassis2026skills,deng2026atomistic} or proposed for update from logged sessions under review\cite{du2026deploy}, our skills were earned on real analyses and validated against an expert, and by a blind repetition.
Agents that learn on the job\cite{vriza2025} or keep a long-term memory\cite{du2026eaa} carry knowledge within one deployment; here the knowledge is curated by the expert, versioned with the toolkit, and aimed at an ill-posed inverse problem.
They also suggest a division of labour: packages keep the tested implementation of each operation, and a procedure that becomes stable moves into them; skills keep what depends on the dataset, when to apply an operation, how to tell that it failed, and what to try next.
A skill is, in effect, an executable methods section that any user's agent can run and any person can read, version and cite.

Strongly strained crystals remain the frontier, for the agent as for experts.
However, we expect that agentic AI will help improve data quality as well as analysis.
Agents can watch the measurement, alert the scientist to problems and suggest what to try next, such as suggesting acquisition parameters that give the required quality at the lowest dose.
At ID01, future experiments will also enable quick switching from BCDI, where measurements are fast but sensitive to expert judgement and phase retrieval priors, to e.g. Bragg ptychography or Bragg coherent modulation imaging (BCMI)\cite{bcmi}, slower / case dependent measurements that can offer more robust solutions, with skills that transfer across techniques.
Skills are plain text over open packages, so other beamlines and facilities can adopt and adapt them, and every beamtime extends them.

\section*{Methods}

\subsection*{Agent and environment}
The agent was Claude Opus 5.5 in Claude Code on the ESRF cluster, with a shell, file reading (including rendered images) and editing, and Slurm job submission.
Phase retrieval ran on GPU nodes and everything else on CPU nodes.
An instruction file read at the start of every session sets the rules: the agent writes only in its own folders, reads raw data and other people's results without modifying them, uses a bounded number of GPUs, keeps a dated logbook, and never sends a command to the instrument.
Over the training analysis, the agent produced 1,958 model turns and 2.0 million output tokens, with 22 million tokens written to and 821 million read from the prompt cache, about US\$310--380 at list prices at the time of writing; a second model was consulted as an advisor late in the analysis (Fable 5.2).
The blind repetition used the same model.
The training analysis's 3,018 cluster jobs used 112 GPU-hours, mostly on V100 boards (300~W maximum\cite{nvidiav100}, at most about 34~kWh), and 217 CPU core-hours.

\subsection*{Runners and tests}
A runner takes one scan from raw frames to a post-processed object as three dependent cluster jobs (preprocessing, phasing, post-processing), with every parameter read from the experiment's parameter file and every figure of merit written to a table.
Runners are restartable and are used identically by the agent, the watcher and users.
Code changes are made on branches of the toolkit or of the packages, checked with a linter, unit tests and a regression suite run on the cluster before use, and reviewed by the package developers before they are merged.
Commands for the instrument are written as scripts by code tested against a mock of the control-system session; the scientist runs them.

\subsection*{BCDI data, phasing and validation}
The 43 rocking scans comprise 18 of the twinned crystal, 11 of the moderately strained crystal and 14 of the strongly strained crystal.
The phase range of the expert's final reconstructions (1st to 99th percentile of the phase inside the support) has a median of $1.2\pi$, $1.8\pi$ and $2.0\pi$ for the twinned, moderately and strongly strained crystals; only the strongly strained crystal exceeds $3\pi$ (three scans, up to $4.3\pi$), while the root-mean-square heterogeneous strain is the same for all three crystals (median 0.016--0.017\%).
Detector gaps were masked in every method, and neighbouring peaks were removed by clustering\cite{alienclustering}.
The default recipe used about 30 runs of hybrid input--output (HIO), relaxed averaged alternating reflections (RAAR) and error reduction (ER) with shrink-wrap and a refined point-spread function; the best runs by amplitude homogeneity were combined by mode decomposition.
As a baseline, the expert's sequence (400 HIO, 1000 RAAR and 300 ER cycles, as in his own runs) was applied to the scans of the two strained crystals from an autocorrelation support with a fixed threshold and isosurface; a reconstruction matched the expert's if the R-factor between the two complex objects, after registration and choice of the conjugate (\texttt{PyNX} \texttt{match2}), was below 0.25, which held for 6 of the 24 scans.
A result was accepted if the first mode weight exceeded 0.95, the retained runs agreed, the solidity of the support was at least 0.85 (0.80 for the twinned crystal) and its shape agreed with the crystal's other scans.
Solidity is 0.88--0.99 for correct supports of these faceted crystals and 0.63--0.75 when shrink-wrap carved the object.
For the strained crystals, reconstructions from a support shared along each series were replaced by reconstructions from each scan's own outline: \texttt{ConvexAD}\cite{masto2026convexad} with gaps masked in its loss, its support-size weight on the plateau where the outline no longer depends on it, and the convex hull, dilated by three voxels, kept fixed for 40 random starts.
The best run reproduced the earlier object (support overlap 0.92--0.98) on 22 of the 25 scans and fitted the data better on all 25 (Poisson likelihood, median 7.4\%); it replaced the earlier reconstruction on 21 scans.
Final reconstructions were chosen from the agent's own criteria, never from the comparison with the expert.

\subsection*{Comparison with the expert}
Reconstructions were post-processed with \texttt{cdiutils} into the laboratory frame.
The expert's support and strain were resampled onto the agent's 10~nm grid and aligned by the translation that maximises their overlap, after testing the conjugate (inverted) object.
The Dice coefficient was computed on the supports, and the Pearson correlation and root-mean-square of the heterogeneous strain on their common volume.
The comparison covers the 40 scans with a final expert reconstruction; minima are 0.85 (Dice) and 0.64 (strain correlation).
On the 21 replaced scans the median Dice rose from 0.95 to 0.97 and the median strain correlation fell from 0.95 to 0.89, a decrease on reconstructions that fit the data better that we have not explained.
The expert's results were available during the training and served to evaluate methods while they were developed, so this comparison is independent only in that they never entered a reconstruction; the blind repetition removes this limitation.

\subsection*{Blind repetition}
A new agent session received a brief: the scan list, the reflection, the detector and the paths to the raw data, the beamline logbook and the toolkit.
It was forbidden to read the expert's results, the earlier analysis, the training logbooks and the agent's memory, and to write outside its own results folder.
An orchestrating session dispatched analyst agents for preprocessing, phasing and final post-processing, and a separate reviewer agent judged each step from its figures and tables, returning pass, fix or a question for the scientist; at most two fix rounds were allowed per step.
The reviewer also searched each analyst's transcript for reads of forbidden paths and found none.
The budget was 60 GPU-hours with at most four GPU jobs at once.
The blind finals were judged by the reviewer agent only; the expert did not inspect them before the comparison.
After all finals were fixed, the comparison with the expert and with the campaign was computed with the code of the comparison above, on the agent's 10~nm grid. Of the 43 scans, 19 were phased, 13 phased with a flag, 4 flagged, 6 not phased and 1 rejected; on the 35 comparable scans the medians were Dice 0.962 and strain correlation 0.948 against the expert (campaign 0.968 and 0.948), with a per-scan difference from the campaign of $-0.007$ (Dice) and $+0.002$ (correlation).
Eight of the ten final reconstructions of the most strained crystal started from a support found freely on other scans of the same crystal; starting from the scan's own autocorrelation gave sheets.
The working times of the two analyses were recorded on different clocks and are not compared; their GPU-hours are.

\subsection*{Data from another synchrotron}
Asked to analyse BCDI data from another synchrotron, with a different diffractometer, detector and file format, the agent wrote the loader and calibration, phased all 25 scans of three crystals and delivered a slide deck in three hours and 9.0 GPU-hours, with nine scans validated by its criteria and the others marked with the reason; after review of the deck, 14 were validated.
A second dataset of 72 scans took about 19 hours overnight (20 GPU-hours), with 16 of 70 scans validated, no scan moved during the series, so the failures were phasing failures.

\subsection*{Analysis during the beamtime}
The watcher reads only the metadata of the data file, so that it can run every few minutes.
A scan is taken when it is a rocking scan whose end time is written and whose number of frames matches the requested one.
It is assigned to a crystal when the diffractometer and stage positions agree, within a tolerance, with the latest scan of exactly one known crystal; a new position opens a new crystal, and ambiguous scans are listed for the scientist.

\subsection*{Deployment}
Users run the agent on the facility's remote-desktop service VISA, in the sandbox of the facility's agent platform (AiDA), which allows it to write only in the experiment's folder; its tools for the control system only read.
Cluster jobs are submitted through a Slurm server of the Model Context Protocol that writes only in the user's results folder.
The toolkit is distributed as a read-only release with an environment module; the user's folders link to the skills of that release, and each result records the version that produced it.
The links are refreshed at every start, so a later re-analysis uses the current release, and the release in use is logged at each start.
Feedback files are reviewed on a branch of the toolkit after the beamtime; generic rules enter the skills, anything specific to a sample stays in the experiment.

\subsection*{Use of AI in preparing this manuscript}
Claude (Anthropic) drafted the manuscript and the figures from the authors' instructions, the logbooks and the result tables; the authors revised the text, checked every number against the tables and every reference against the publisher's or arXiv's record, and take full responsibility for the content.

\section*{Data availability}
The BCDI data were collected at beamline ID01 of the ESRF and are available at \url{https://doi.org/10.15151/ESRF-ES-2159913919}\cite{esrfdata}, under the ESRF data policy (open after the embargo period, earlier from the corresponding author on reasonable request).
The data and scripts behind every figure are in the paper's repository.

\section*{Code availability}
The skills, runners, shared code and experiment template are maintained in the beamline toolkit, \url{https://gitlab.esrf.fr/simonne/id01-agents-toolkit}, in the open Agent Skills format; the version described here is tagged \texttt{paper-npj-2026-12-17}. It is distributed under the MIT licence. \texttt{PyNX}, \texttt{cdiutils}, \texttt{alienclustering}, \texttt{ConvexAD}, \texttt{sxdm} and \texttt{darfix} are open source.

\section*{Author contributions}
D.S. collected the data, designed the study, supervised the agent, analysed the results and wrote the manuscript.
E.B. built and maintains the deployment of the agent to users, with help from V.F.-N.; E.B., V.F.-N. and S.J.L. tested the agent.
E.J. provided funding for sample preparation and S.M. helped collect the data.
T.U.S. leads the beamline group and supported the project. S.J.L. provided expert advice and guidance.
All authors reviewed the manuscript.

\section*{Competing interests}
The authors declare no competing interests.

\bibliographystyle{unsrtnat}
\bibliography{references}

\clearpage


\section*{Supplementary material}

# Supplementary Information for “Language-model agents trained on expert analyses reconstruct coherent X-ray diffraction data”


David Simonne[1,2,*], Ewen Bellec[1], Vincent Favre-Nicolin[1], Tobias U. Schülli[1], Ericmoore Jossou[2], Sayantan Mondal[2] and Steven J. Leake[1]

[1]ESRF, The European Synchrotron, 71 Avenue des Martyrs, 38000 Grenoble, France

[2]Materials in Extreme Environments Laboratory, Massachusetts Institute of Technology, Cambridge, MA 02139, USA

[*]Corresponding author: simonne@esrf.fr


## Supplementary Figure 1

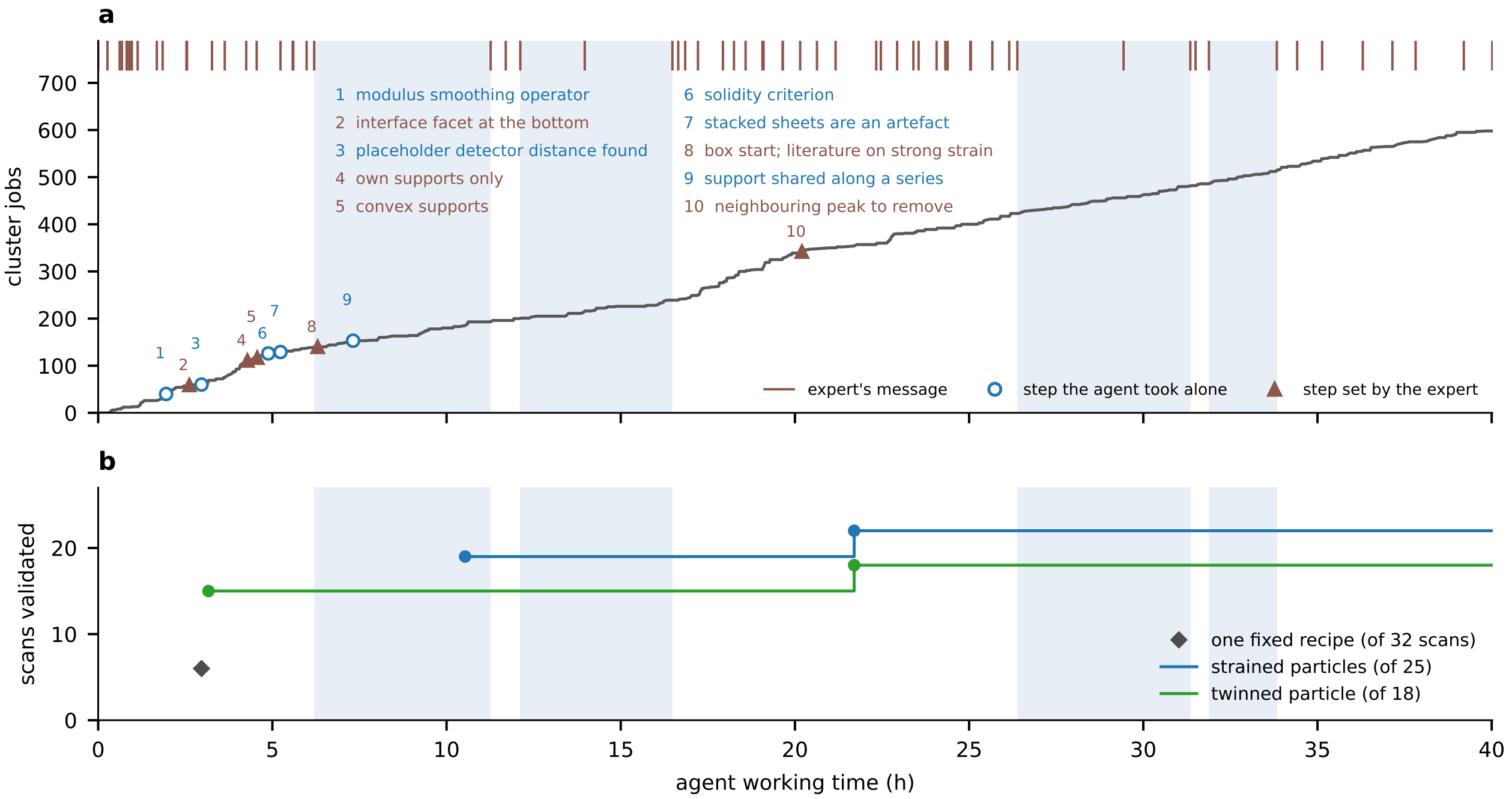


**Figure S1 How the BCDI skills were learnt.** Time is the agent’s working time, with pauses longer than 10 min removed. **a**, Cluster jobs submitted by the agent (an array counted once). Ticks at the top, the expert’s messages; shaded, stretches of at least 1.5 h of work without a message. Numbered markers: steps the agent took on its own (circles), such as a new operator, a calibration error found or a new figure of merit, and steps set by the expert (triangles), such as a physical prior or a rule of conduct. **b**, Number of scans validated by the agent, at the milestones recorded in its logbook, for the strained particles (25 scans) and the twinned particle (18 scans); the diamond is the number of scans on which one fixed recipe matched the expert (6 of 32). Activity after the last milestone concerns particles not discussed in the paper.

# Supplementary Figure 2

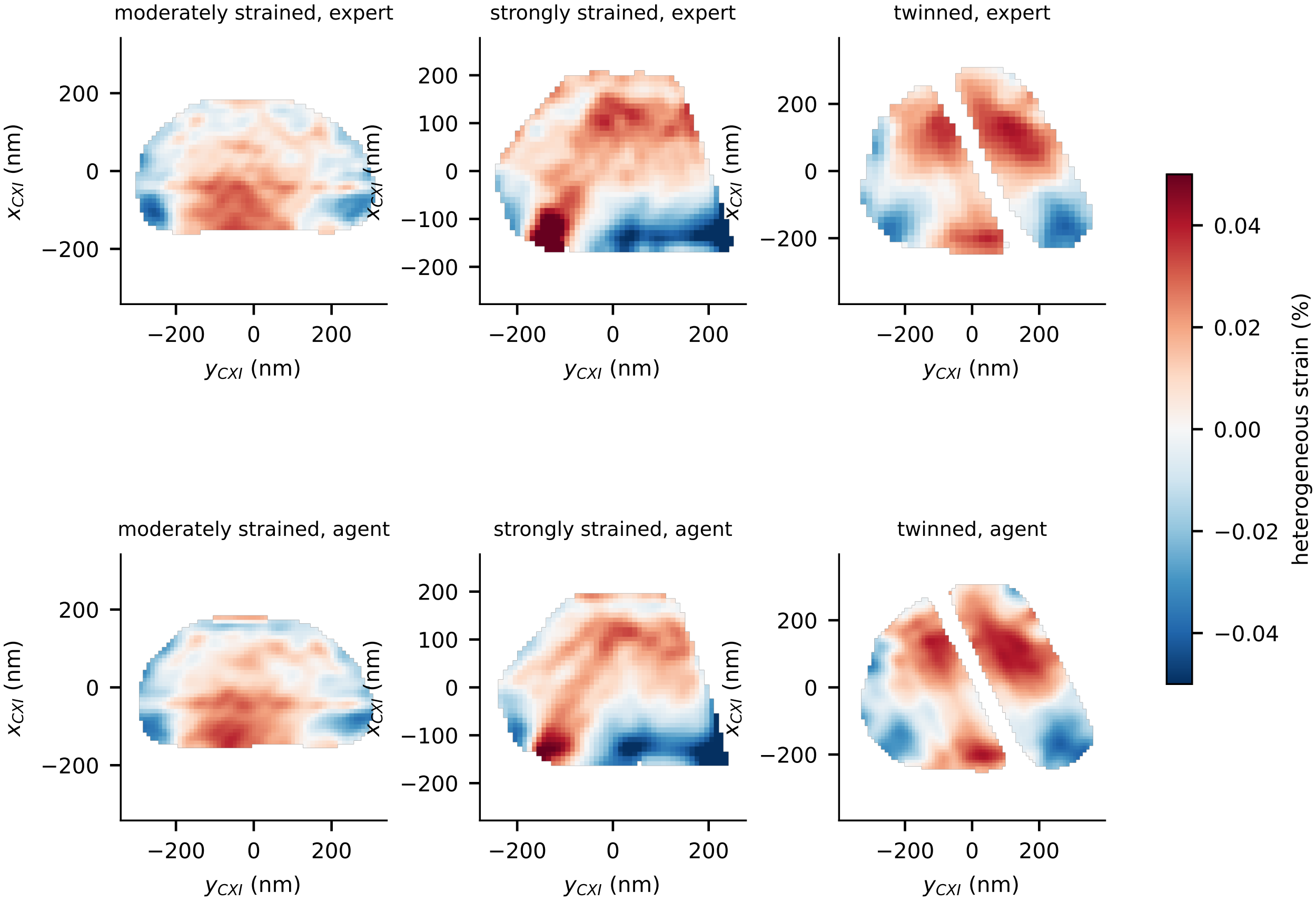


**Figure S2 Central strain slices, expert (top) and agent (bottom).** Heterogeneous strain in a slice through the centre of mass, for one scan of each particle: moderately strained, strongly strained (in its most asymmetric state) and twinned. Each reconstruction is shown on its own voxel grid (expert 10–18 nm voxels, agent 10 nm). The low-amplitude gap between the two domains of the twinned particle is physical and was kept open in both analyses; the mean heterogeneous strain over each crystal, set by the reference chosen for the peak centre to within one reciprocal-space pixel (about 0.02%), is subtracted from each slice, as in the correlation and rms of Fig. 2.

# Supplementary Figure 3

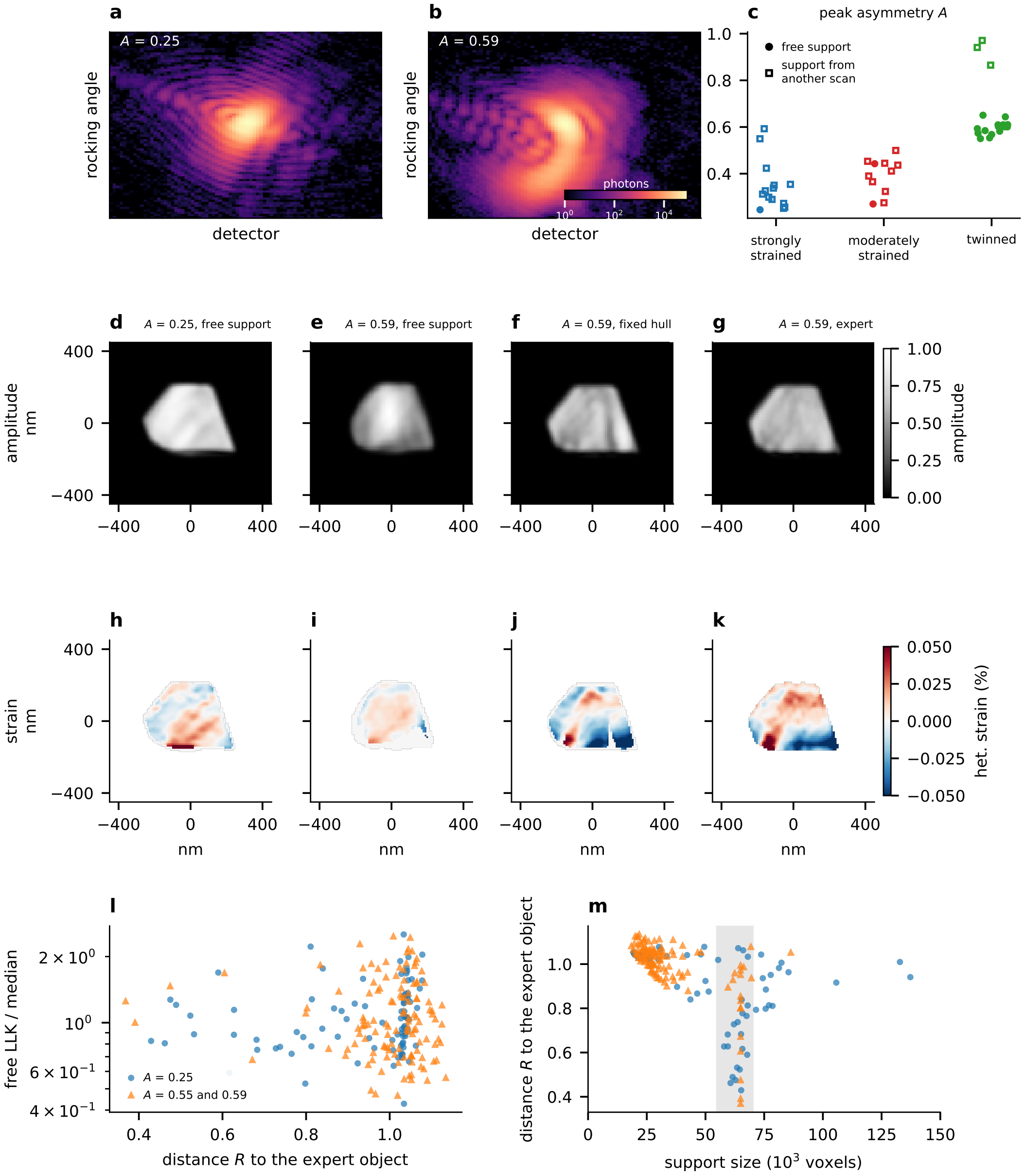


**Figure S3 Why the likelihood does not identify the correct object of a strongly strained crystal.** **a**,**b**, Intensity of the Bragg peak of the strongly strained particle in the plane of the rocking angle (log colour scale in photons, each panel up to its own maximum), in its least ($A = 0.25$) and most ($A = 0.59$) asymmetric states ($A$, Supplementary Note 3). **c**, Peak asymmetry of every final scan, with the support that solved it: the scan's own free support (filled) or a support from another scan of the same particle (open). **d–g**, Normalised amplitude and **h–k**, heterogeneous strain, in a slice through the centre of mass: the least asymmetric state with a free support (d,h); the most asymmetric state with a free support, which collapsed (e,i); the same state with the convex hull of the least asymmetric object kept fixed as support, the earlier reconstruction later replaced by one from the scan's own outline (f,j); and the expert's reconstruction of that state (g,k). **l**, Free log-likelihood, normalised by its median for each scan, against the distance $R$ between each phasing run and the expert's object, for the least and the two most asymmetric states; $R \approx 1$ is an unrelated object. **m**, Same runs against the size of their support; grey band, the size of the expert's object.

# Supplementary Table 1

**Table S1 From packages to skills.** The packages the agent uses for each technique, what the skills add around them, and the code the agent contributed, committed to branches of the developers’ forks for review.

| Package | What it provides | What the skills add | What the agent contributed |
| --- | --- | --- | --- |
| PyNX[1], cdiutils[2] | GPU phase retrieval, mode decomposition; BCDI pipeline from frames to strain | Diagnosis of the peak, choice of support and strategy, physical figures of merit, surface per particle, facets | Modulus smoothing and support-floor operators; a fix of the likelihood with a point-spread function; interactive phasing; coarse-to-fine phasing, depth profiles, facet density |
| alienclustering[3], ConvexAD[4] | Removal of parasitic peaks; convex polyhedral support | When to use them and how to check them | Clustering moved into cdiutils; masked loss and per-particle support weight for ConvexAD |
| PyNX (probe), Bragg ptychography code | Probe and three-dimensional Bragg ptychography reconstruction | Acquisition planning, probe propagation, quality metrics | Planning tool; per-angle refinement, memory use, a transform fix |
| sxdm[5], XSOCS[6] | SXDM file access, maps, reciprocal space | Live inspection, drift, detector regions, strain tensor from three reflections | Five-dimensional and three-reflection analysis, moved into the package |
| darfix[7], in-house DFXM code | DFXM reduction and per-pixel moments | Series inventory, background, geometric strain gradient | Streamed moments, thresholds, geometric correction |
| Beamline control | Instrument control (run by the scientist) | Finding and aligning particles | Script for visiting, aligning and measuring particles, tested on a simulated session |

# Supplementary Note 1: an excerpt of a skill

The first lines of a skill (its *description*) are read at the start of every session; the rest only when a task matches. The excerpt below is from the BCDI workflow skill, as published with this paper (Code availability), and shows the kind of judgement a skill records: how to look at phase retrieval, which numbers can be trusted, and what helped.

```
---
name: bcdi-workflow
description: Standard BCDI analysis of an experiment folder, raw data to strain,
  surface, depth, defects and facets, with fixed review points. Use to start,
  continue or resume a BCDI analysis.
---
## Phasing: look, then decide
```

```
- Prefer a per-scan recipe built from what the object does over blind batches:
  on a few random starts, apply the operator chain in short blocks (e.g. 100
  cycles) and look after each block at the object (amplitude and phase cuts,
  amplitude histogram, observed vs calculated intensity) and its numbers (LLK,
  free LLK, support size, modulus fill, CV of the amplitude inside the object).
  Then run the recipe from many random starts, keeping only those that pass.
- LLK and free LLK do not separate a dense core in a weak halo from the right
  homogeneous object (close values; the lowest free LLK can be the wrong one).
  Rank and gate with modulus metrics (fill, CV) as well as LLK.
- The outcome is usually set after the first HIO block: gate starts on the fill
  there, threshold from the scan's own traces, never carried to another scan.
- Detector gaps and bad pixels: always masked, including in any method whose
  loss has no mask.
```

## Supplementary Note 2: interactive phasing and ConvexAD

In interactive phasing, one PyNX object is kept on a GPU and operator chains are applied in blocks of about 100 cycles; after each block the agent looks at amplitude and phase cuts, observed against calculated intensity, the likelihoods, and the fill and spread of the modulus. The likelihood did not separate a dense core in a weak halo from the correct object, so random starts were kept only if the modulus filled the support after the first hybrid input–output block, with a threshold set per scan from its own traces. A phase-preserving smoothing of the modulus, added by the agent to a branch of PyNX, was applied in every hybrid input–output and RAAR cycle with a strength chosen per particle (0.1–0.25). On the five validated scans of that experiment, the weight of the first mode rose on four (from 0.89–0.96 to 0.96–0.98) and was unchanged on the fifth, with unchanged lattice parameters and strain. In the same work the agent found that the likelihood computed by PyNX after a point-spread function had been set omitted the scale factor of the Fourier transform, whereas the values printed during the cycles were correct.

The agent learnt ConvexAD[4] from the authors’ package: it reproduced their simulations and, on one of their published datasets, their object (agreement 97%) when run, as they did, on unbinned data. On new data, two changes were needed and are now in the skill: the detector gaps are excluded from its loss, and the support-size weight is chosen per particle, on the plateau where the size of the outline no longer depends on it.

## Supplementary Note 3: peak asymmetry

Inhomogeneous strain breaks the centrosymmetry of a Bragg peak, except for centrosymmetric strain fields[8]; to a good approximation the symmetric part of the intensity comes from the shape of the crystal and the antisymmetric part from the phase[9]. Before phasing, the agent computes $A = \sum |I - I_{\mathrm{r}}| / \sum (I + I_{\mathrm{r}})$, where $I_{\mathrm{r}}$ is the intensity inverted through the centre of mass of the peak. Over the 25 strained scans, a higher $A$ goes with a higher root-mean-square heterogeneous strain in the final reconstruction (Spearman $\rho = 0.44$, $p = 0.03$; $0.64$ against the expert’s reconstructions). $A$ is blind

to centrosymmetric strain and is raised by a twin domain or a neighbouring peak, so it serves only to rank the scans of a series, for instance to phase the least strained one first.

## Supplementary Note 4: resources of the BCDI analysis

All counts cover the whole BCDI analysis on which the skills were learnt, which also included two particles not discussed in the paper. The agent's cluster jobs left 3,232 log files, it examined 146 rendered images and kept a 1,032-line logbook. Its results for the three particles discussed occupy 0.39 TB after it deleted superseded variants, against 42 GB for the expert's processed data; most of the difference is phasing variants kept as evidence for the decisions in the logbook.

## Supplementary Discussion

Several questions are not settled by this work. Who reviews and versions skills that are shared between facilities, and how are they cited? How are the records of expert supervision, valuable for training future models, kept in the public domain? How should students combine the speed that agents offer with the hands-on learning that lets them recognise when a result is wrong? A shared skill repository with a test set of known ground truth, on which any model, commercial or open-weight, can be scored, would allow the community to address them.


\end{document}